\PassOptionsToPackage{type1,nofontspec}{XCharter}
\documentclass[11pt,a4paper]{googledeepmind}
\ifdefined\XeTeXversion\microtypesetup{tracking=false}\fi
\usepackage[authoryear,sort&compress,round]{natbib}
\usepackage{gdm-colors}
\usepackage{bm}
\usepackage{multirow}
\usepackage{array}
\usepackage{float}
\usepackage{subcaption}
\usepackage{amsmath}
\usepackage{booktabs,graphicx}
\usepackage{fontawesome5}
\usepackage[nameinlink,noabbrev]{cleveref}

\newcolumntype{Y}{>{\raggedright\arraybackslash}X}
\newcolumntype{L}[1]{>{\raggedright\arraybackslash}p{#1}}

\newcommand{\tabhead}[1]{\textbf{#1}}
\graphicspath{{Figures/}}
\hypersetup{pdftitle={KwaiMuse Technical Report},pdfauthor={KwaiMuse Team},
  colorlinks=true,linkcolor=RoyalBlue,citecolor=RoyalBlue,urlcolor=RoyalBlue}
\fancypagestyle{kwaimusefirst}[firststyle]{%
  \fancyhead[L]{\includegraphics[width=84pt]{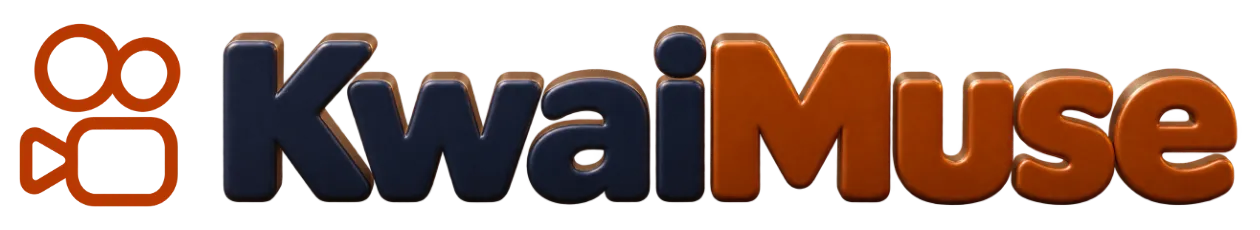}}%
}
\newcommand{\projecturl}{https://github.com/KwaiMmu/KwaiMuse}
\newcommand{\projectlink}{%
  \normalfont\fontsize{10}{13}\selectfont
  \href{\projecturl}{\textcolor{black}{\faGithub}\hspace{0.5em}%
    \textcolor[HTML]{001B87}{\texttt{\projecturl}}}%
}
\title{KwaiMuse Technical Report}
\author{KwaiMuse Team\\\protect\projectlink}
\renewcommand{\today}{}
\begin{document}

\begingroup
  \renewcommand{\abscontent}{}
  \maketitle
  \thispagestyle{kwaimusefirst}
  \vspace{-17pt}
\endgroup

\begin{figure}[H]
  \centering
  \includegraphics[width=5.3in]{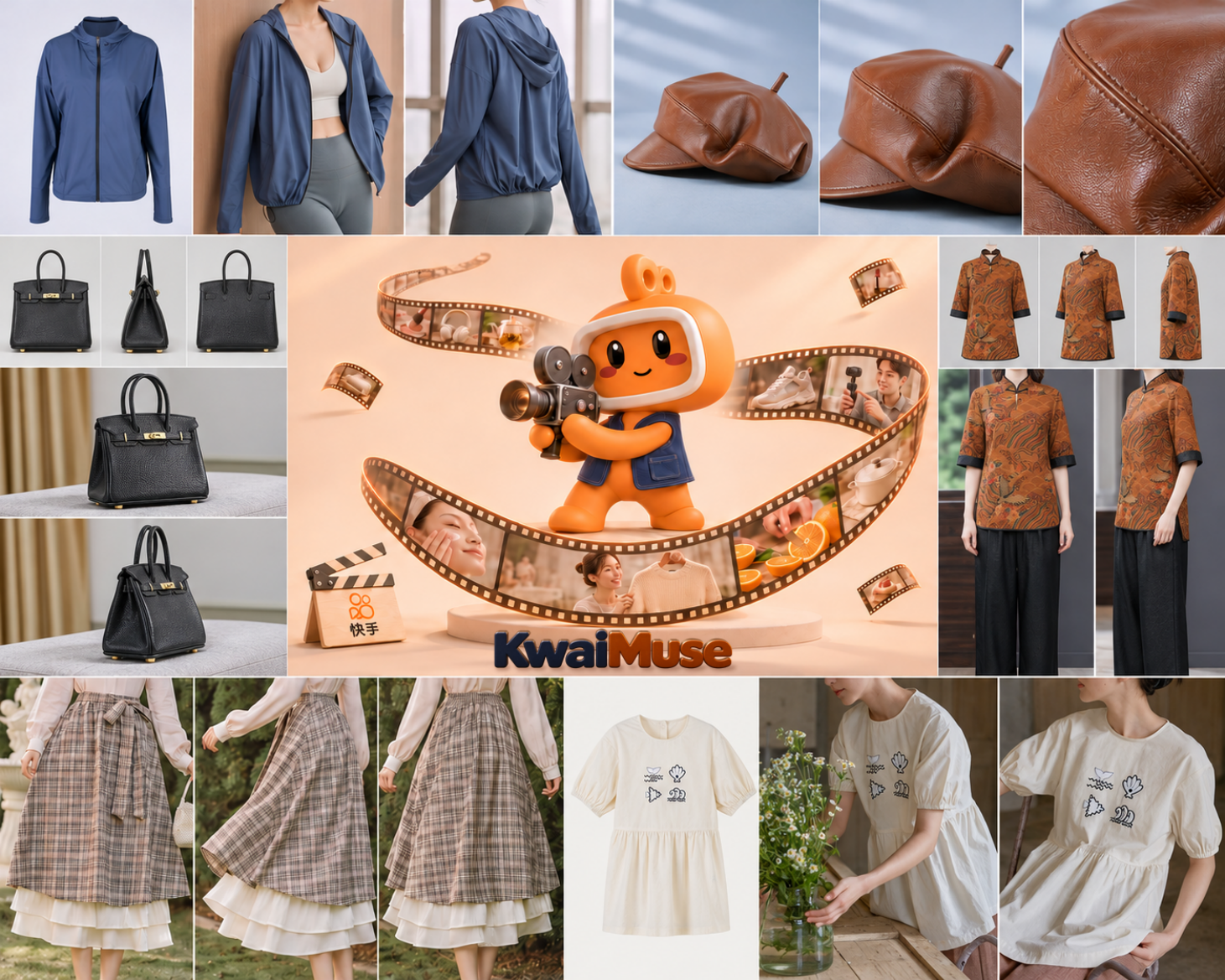}\par
  \vspace{4pt}
  \includegraphics[width=\linewidth]{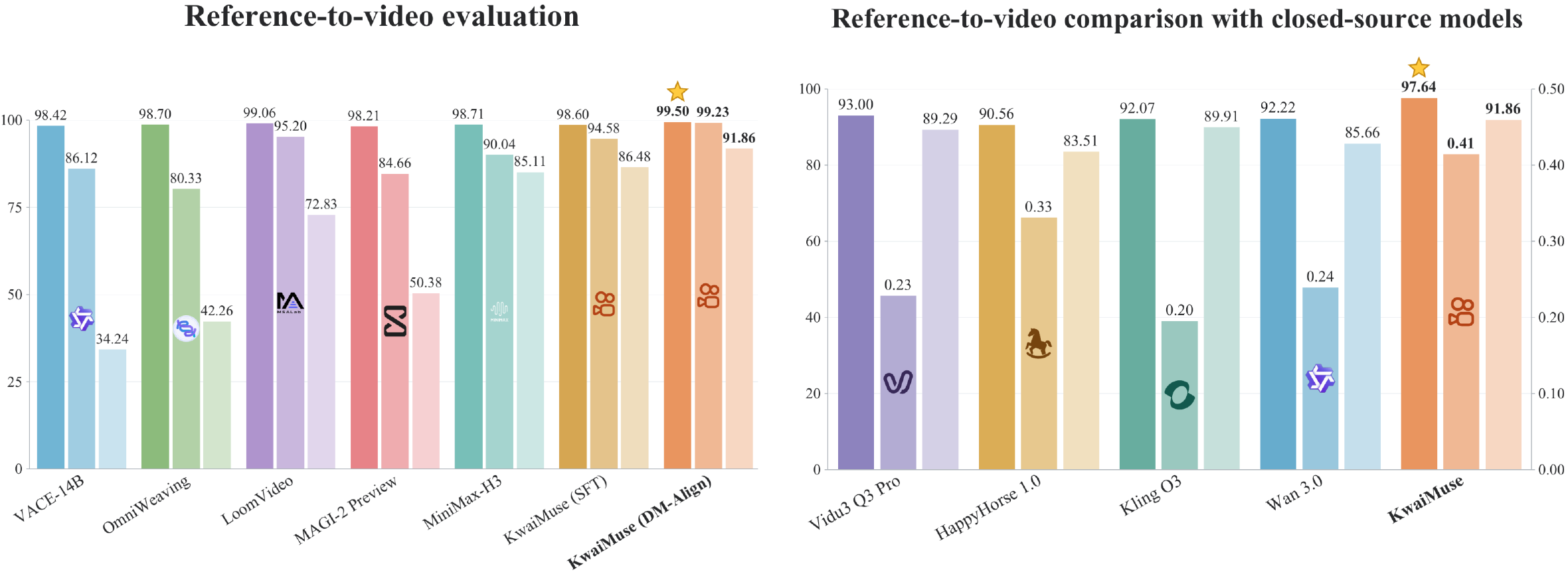}
  \caption{Top: Examples of e-commerce product videos generated by
  KwaiMuse. Bottom: Quantitative comparisons on the E-ComVideoBench
  reference-to-video task. The left panel compares KwaiMuse with other
  reference-to-video methods on motion smoothness, subject consistency,
  and the anomaly-free rate. The right panel compares KwaiMuse with
  closed-source models on subject consistency, audio--visual alignment,
  and the anomaly-free rate. Within each group, the bars follow the
  order in which the metrics are listed. KwaiMuse achieves the highest
  score on all three metrics in each panel.}
  \label{fig:product-presentation}
  \label{makedewenhappy}
\end{figure}

\clearpage

\section*{Abstract}
{\small

Video generation models can now synthesize compelling content with smooth motion, yet e-commerce applications impose additional requirements on representation. Product videos must faithfully preserve brand features and structural details, present each product from suitable viewpoints, and maintain plausible and continuous interactions. We present KwaiMuse, a video generation framework that combines high-quality synthesis with domain-specific capabilities for e-commerce. KwaiMuse integrates a commerce-oriented data pipeline, a Skill-guided prompting mechanism, a joint training strategy, and a dedicated E-ComVideoBench. The data pipeline constructs approximately 288K video–text pairs through quality filtering, systemic annotation, and multi-granularity caption refinement. We develop presentation Skills from high-performing videos. It can expand brief user requests into product-appropriate prompts. We perform supervised fine-tuning on general and e-commerce data, adapting the model to multiple reference types, including multi-view images and diverse keyframes. We then apply specialized rewards to improve overall video quality. For few-step generation, we develop a joint training strategy, allowing the quality of the final demonstration to guide earlier denoising steps. We introduce E-ComVideoBench to evaluate visual quality, consistency and product fidelity. KwaiMuse achieves the highest imaging quality and motion smoothness among the evaluated image-to-video systems. Among the evaluated closed-source baselines, KwaiMuse surpasses Vidu Q3 by 8.74 \% and ranks first on three of the four audio-visual alignment metrics. In pairwise human evaluations, KwaiMuse holds an overall preference advantage over HappyHorse 1.0, with its strongest result on product fidelity. Evaluators prefer KwaiMuse to Kling O3 on all four dimensions, with the largest margin in audio-visual alignment.

\par
}

\setcounter{tocdepth}{2}
{\small
  \setlength{\parskip}{0pt}
  \tableofcontents
}

\clearpage

\section{Introduction}
\label{sec:introduction}

Recent video generation models (\cite{ref4, ref5, ref6}) have made substantial advances in visual quality and motion complexity, enabling the synthesis of dynamic scenes from textual instructions and visual references, with control over subject actions and camera motion. Applications of generative visual models now span controllable visual narratives (\cite{ref1}), video storytelling (\cite{ref2}), and digital advertising (\cite{ref3}). In e-commerce, however, a single product may require several demonstrations to communicate its appearance, structure, and use. For example, a video of a handbag must faithfully preserve the product’s branding throughout the display and depict physically plausible interactions. Presentation choices also vary by product: garments may be shown on moving models, whereas appliances may require their operation. For each new product, merchants must decide which features to demonstrate, prepare the item for filming, shoot the demonstration, and edit the footage. Because merchants update their catalogs frequently, repeating this entire process for every new item creates a substantial cumulative workload, especially when a single product requires several videos. These demands make an E-Commerce video generation for merchants seeking to scale production while reducing the effort of designing.

\noindent General-purpose video generators cannot be adopted unchanged for e-commerce production, since their objectives and evaluation criteria do not fully capture product-specific requirements. As viewpoints, poses, and motions change, brand marks, material textures, and key components must remain faithful to the reference images, because even brief distortions can misrepresent the product (\cite{ref12, ref10}). Product videos must also maintain physical plausibility, smooth motion, and audio–visual alignment while jointly interpreting multiple reference images (\cite{ref9}). Attracting users further calls for different display strategies across products, yet standard video generation objectives do not explicitly target the expansion of brief requests into product-appropriate presentation instructions (\cite{ref7, ref8}). Existing video generation datasets, training objectives, and evaluation protocols are not organized around these combined commercial requirements (\cite{ref11}).

\noindent We address these requirements through three components: a pipeline for constructing training data from merchant videos, presentation Skills that expand brief merchant requests into product-specific generation prompts, and an evaluation framework that combines a benchmark for product demonstrations with corresponding reward signals for training. Together, these three components form \textbf{KwaiMuse}, our framework for e-commerce video generation.

\paragraph{A commerce-oriented data pipeline.} Merchant videos vary widely in length, visual quality, and shot structure, making raw footage difficult to use directly as reliable training supervision. We build a pipeline that filters and organizes raw merchant footage into clear, coherent product demonstrations, paired with diverse reference inputs and commerce-specific descriptions (Section~\ref{sec:data}). Quality Curation safeguards footage quality through hybrid screening at the clip level; Sample Composition extends reference and shot coverage through reference pairing and temporal recomposition; Display Annotation organizes commercial presentation semantics through a structured taxonomy; and Caption Refinement produces grounded, multi-granularity instructions through Skill-guided VLM captioning. Together, these stages provide faithful product depiction and controllable demonstrations across varied reference and shot configurations.

\paragraph{A Skill-guided prompting mechanism.} Online performance signals indicate viewer response but do not explain which display choices suit a particular product, leaving this experience difficult to apply when merchants provide only brief requests. We develop a mechanism that draws on online presentation experience to expand brief merchant requests into product-appropriate generation prompts. Pattern Discovery identifies candidate display strategies through within-product analysis of CTR and completion rates; Skill Curation consolidates these strategies into reusable Skills through business review and refinement; Prompt Adaptation applies product-aware Skill selection and instantiation to produce instructions suited to the supplied references and user intent. The resulting prompts guide product-appropriate video generation while reducing merchants’ need to specify detailed display plans.

\paragraph{A joint training strategy.} At the model level, standard training objectives and supervised fine-tuning provide limited direct feedback on product-specific quality, while separate optimization for quality and sampling efficiency can introduce instability or compromise earlier gains. We adapt MiniMax-H3 (\cite{ref39}) to e-commerce through three training phases: SFT, Reward Alignment, and Joint Optimization (Section~\ref{sec:skills}). SFT uses curated general and e-commerce examples to refine product fidelity and display control across diverse reference configurations and presentation instructions. Reward Alignment starts from the SFT policy and performs online reinforcement learning jointly guided by multiple frozen reward models. General presentation rewards (\cite{ref16, ref17}) assess instruction adherence and perceptual quality; reference-grounded fidelity rewards target product-detail preservation; and spatiotemporal anomaly rewards (\cite{wang2026cac}) discourage physically implausible behavior. Cross-modal semantic rewards (\cite{girdhar2023imagebind,wu2023clap}) complement these signals for audio-enabled tasks. Joint Optimization adopts DMD-X for reward-guided few-step distillation, retaining teacher supervision during preference learning to preserve generation quality, stabilize optimization, and reduce sampling cost.

\paragraph{E-ComVideoBench.} A general video generation benchmarks (\cite{ref13, ref14}) do not sufficiently assess product-specific presentation requirements, so their scores offer an incomplete basis for judging whether a model is suitable for real e-commerce processes. We introduce the E-ComVideoBench designed around approximately 2K product cases to assess presentation quality and generation efficiency. Case Curation establishes representative coverage through category-stratified sampling; Display Assessment combines reference-grounded scoring with human comparisons to evaluate product fidelity, presentation suitability, and physical consistency. The benchmark provides a consistent basis for comparing e-commerce video systems and diagnosing weaknesses that limit the quality or efficiency of product demonstrations.

Our main contributions are as follows.
\begin{itemize}
  \item We construct a bilingual e-commerce video dataset that pairs single- and multi-shot demonstrations with product views or reference keyframes and captions describing how each item is presented.
  \item We develop presentation Skills that translate brief merchant requests into product-specific instructions for selecting views, demonstrating features, and directing motion.
  \item We jointly optimize distribution matching and reward-based preference alignment for few-step generation, and introduce E-ComVideoBench to evaluate product demonstrations. On its reference-to-video task, DM-Align improves motion smoothness and the temporal consistency of both the subject and the background over SFT, while SFT retains higher product fidelity.
\end{itemize}


\section{Commerce-Oriented Data Pipeline}
\label{sec:data}

This section describes the preparation of training data for e-commerce video generation, covering footage curation, sample composition, display annotation, and caption refinement.

\begin{figure}[tbp]
  \centering
  \includegraphics[width=\linewidth]{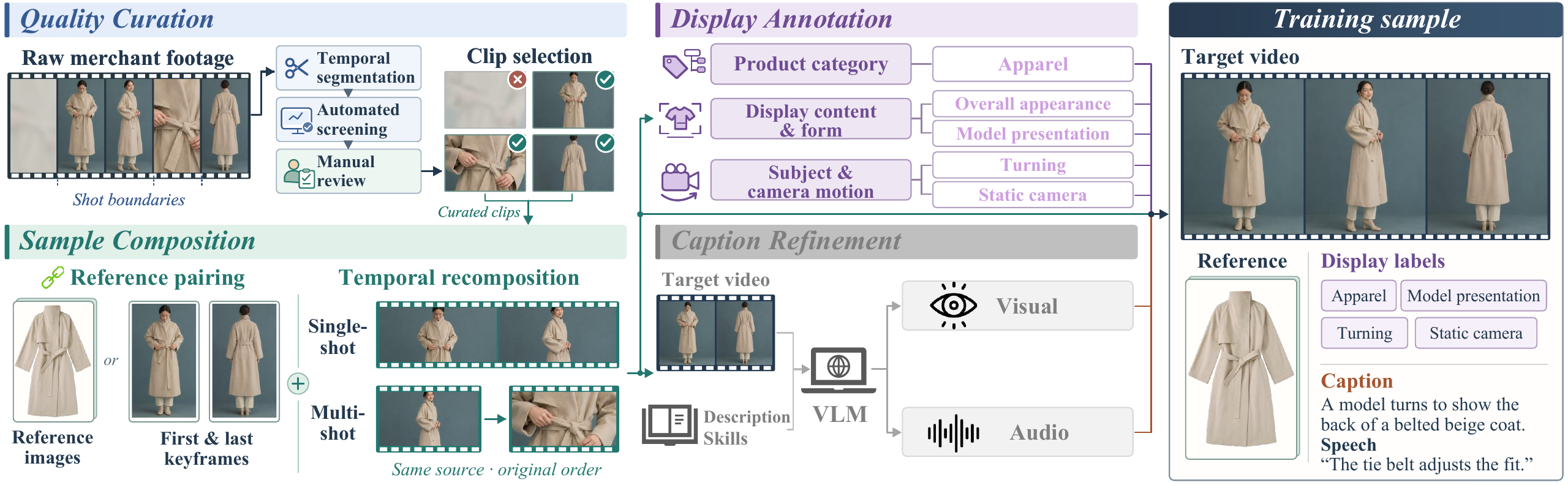}
  \caption{Overview of our data filtering and annotation pipeline. Quality Curation segments merchant-provided footage and filters the resulting clips. Sample Composition pairs each retained clip with reference product images or keyframes. Display Annotation labels product category, presentation style, and motion. Caption Refinement produces a caption describing the clip’s visual and audio content. Each training sample consists of a target clip, its associated visual references, display labels, and a refined caption.}
  \label{fig:data-construction}
\end{figure}

\subsection{Data Pipeline Overview}
\label{sec:data-sources}

Within the commerce-oriented data pipeline (Figure \ref{fig:data-construction}), Quality Curation supplies screened footage to Sample Composition, which organizes the visual training examples. Display Annotation and Caption Refinement contribute structured and textual supervision, respectively, while manual review complements automated quality screening. Together, they convert raw merchant footage and product imagery into reference image–video–caption training samples, integrating curated visual content, varied reference conditions, and commerce-specific descriptions with structured display annotations for e-commerce video generation.

\subsubsection{Functional Organization}

\textbf{Quality Curation} (§\ref{sec:segmentation}). Temporal segmentation divides long merchant videos into shorter clips that respect shot boundaries. Hybrid quality screening then combines automated assessment with manual review to exclude clips with visual defects, unstable motion, or near-duplicate content before annotation. Therefore, defective intervals can be removed while usable portions of the same source video remain available for training.

\noindent \textbf{Sample Composition} (§\ref{sec:display-labels}). Reference pairing links target videos with corresponding product images or video keyframes to support different reference inputs. Filtered single-shot clips remain available as individual training targets, while temporal recomposition combines clips originating from the same source video in their original order into multi-shot sequences. These operations provide supervision across varied reference configurations and shot structures.

\noindent \textbf{Display Annotation} (§\ref{sec:references}). Using a structured commerce taxonomy, it represents product category, display content and form, and subject and camera motion as complementary annotations. The resulting standardized labels make videos of the same product comparable, supporting analysis of display patterns associated with stronger online engagement.

\noindent \textbf{Caption Refinement} (§\ref{sec:captions}). This component constructs commerce-specific textual supervision through Skill-guided VLM captioning. Description Skills direct the VLM to describe observable product attributes and display sequences. Qwen3-VL describes visible product attributes and the sequence of display actions. Qwen3-Omni annotates the source audio track separately. Each training record uses a single Chinese or English natural-language prompt assembled from these descriptions and the image roles, providing varied textual conditions grounded in the target video.
\subsection{Quality Curation}
\label{sec:segmentation}

Quality Curation forms the quality gate between raw footage and downstream data construction. It comprises three stages with complementary responsibilities: Temporal Segmentation establishes shot-based units for clip-level quality decisions; Automated Quality Screening examines visual quality, temporal coherence, content interference, and redundancy; and Human Quality and Display Review adds perceptual assessment and product-display judgment to determine which clips are retained for subsequent processing.
\subsubsection{Temporal Segmentation}
\noindent Segmentation Procedure extract candidate clips through two successive operations, first separating shots in the source video and then selecting shorter demonstration intervals within those shots.

  (1) Shot partitioning. TransNetV2 (\cite{ref18}) predicts shot transitions from consecutive video frames, dividing long merchant videos into continuous single-shot intervals. These intervals establish the boundaries within which subsequent temporal extraction operates, preventing candidate demonstrations from spanning unrelated shot changes.

  (2) Within-shot extraction. Long shots are further prepared as shorter candidates, using approximately 15 seconds as the working clip length. For person-centered demonstrations, such as garment displays, temporal extraction additionally considers the subject’s motion to help retain complete actions. Grounding DINO (\cite{ref19}) locates the presenter, Grounded SAM (\cite{ref20}) extracts the person foreground, and Co-Tracker (\cite{ref21}) tracks points across frames. Displacements of the tracked points provide motion cues for identifying active demonstration intervals, allowing clip selection to account for the displayed action alongside duration.

\noindent\textbf{Candidate Output and Screening.} Each candidate clip is recorded with its source-video identifier and original sequence order before entering Automated Quality Screening. Screening decisions are made separately for each clip, so defects in one part of a long video do not automatically lead to rejection of the entire recording. Clips that pass automated screening proceed to Human Quality and Display Review, and the approved footage forms the input for Sample Composition (§\ref{sec:display-labels}).

\subsubsection{Automated Quality Screening}
The screening procedure follows three stages: Basic Quality Checks for visual degradation and frame-level interference, Content Quality Assessment for motion continuity and synthetic-content detection, and Deduplication and Balanced Selection for redundancy control and balanced content coverage.

\noindent\textbf{Basic Quality Checks.} Following Vbench, we screen candidate clips along three complementary dimensions. (1) Resolution and perceptual quality. Low-resolution clips are first filtered out, and the remaining footage is then assessed for visual clarity using a learned quality predictor, which produces perceptual quality scores to support screening for blur, noise, and compression artifacts that obscure product details. These scores are compared with five-level human quality ratings to assess their agreement with perceived degradation. (2) Framing and illumination. Black, white, and blurred borders are detected and cropped to retain the relevant image region. Illumination checks screen for severe overexposure, flashes, flicker, and pronounced brightness transitions that disrupt the visibility of the demonstration. (3) Text consistency. It examines the amount of visible text and compares subsequent frames against the first frame to identify newly introduced text or changes in characters and numbers. The comparison accounts for occlusion caused by subject motion, distinguishing changes in visibility from changes in textual content.

\noindent\textbf{Content Quality Assessment.} Clips passing the basic checks undergo further three assessments. (1) Motion dynamics and continuity. Motion screening targets insufficient dynamics and abrupt discontinuities in product demonstrations. Optical flow between consecutive frames is estimated using RAFT (\cite{ref22}). Average flow magnitude characterizes motion intensity, while its temporal variation identifies abrupt changes in movement. These statistics are used to filter clips with insufficient dynamics or motion discontinuities. (2) Camera stability. Camera shake is assessed through background motion analysis to separate camera disturbance from foreground activity. Moving subjects are masked, and dense optical flow over the remaining background is used to estimate global camera displacement. Accumulating these displacements produces a camera trajectory, which is smoothed with a Gaussian filter. The residual between the original and smoothed trajectories serves as the shake signal for clip filtering. (3) Synthetic-content detection. The collected footage is screened for AI-generated content as part of source-quality control. Real-versus-synthetic classification is performed using Skyra-RL(\cite{ref23}) and VideoVeritas (\cite{ref24}). This check provides an additional source-quality filter alongside the assessments of visual degradation and motion stability.

\noindent\textbf{Deduplication and Balanced Selection.} The quality-screened pool is further organized using designed video embeddings. Embedding similarity supports the removal of highly repetitive clips, while clustering groups related visual content for subsequent sampling. Within this pool, quality scores guide candidate selection, and uniform sampling across clusters reduces the dominance of frequently occurring content and scenes.

\subsubsection{Human Quality and Display Review}
Human Quality and Display Review comprises two assessment components and a final retention and annotation step. Perceptual Quality Scoring evaluates visual degradation and temporal fluency, while Product-Display Usability examines the clarity, naturalness, and completeness of the demonstration. Retention and Annotation records the selection decisions and assigns presentation labels to retained clips for downstream data construction.

\noindent\textbf{Perceptual Quality Scoring.} Reference videos illustrating different quality levels establish the rating standard before annotation (\cite{ref25, ref26}). Noise, artifacts, and blur are evaluated on a five-level scale ranging from severe distortion to no visible degradation. Temporal fluency is scored separately from poor to excellent, considering stuttering, frame drops, and flicker. The opening frame is also examined for black or blurred imagery that prevents a clear initial view.

\noindent\textbf{Product-Display Usability.} Reviewers assess whether the product can be clearly observed and whether its demonstration is natural, continuous, and complete. For garment footage, this requires meaningful clothing-display actions, such as turning, posing, or walking. Uncoordinated movement, artificial playback speed, static-image sequences, and fragmented actions are grounds for rejection. Shot continuity is verified on the segmented candidate clips before subsequent multi-shot composition, ensuring that each retained source clip contains a continuous demonstration.
\subsection{Sample Composition}
\label{sec:display-labels}

Sample Composition constructs training examples across reference configurations and shot structures through reference pairing and temporal recomposition. Curated single-shot clips are retained as individual targets and grouped by source-video identifier for multi-shot construction. Within each source group, neighboring clips that have passed quality curation are concatenated in their original order to preserve the demonstration sequence. Single- and multi-shot targets are sampled at a 1:1 ratio, balancing continuous demonstrations with presentations spanning multiple shots. Each target is paired with corresponding product images or video keyframes, covering product reference images, multiple product views, and opening and ending frames supplied as separate references. Product reference images provide visual evidence of the item’s appearance, while opening and ending keyframes specify the corresponding boundary states.

\subsection{Display Annotation}
\label{sec:references}

Display Annotation represents curated product demonstrations through a shared commerce taxonomy. It comprises two parts: Subject and Presentation Labels identify the subject category, displayed product information, and presentation form; Motion and Camera Labels distinguish subject activity from camera operation.

\subsubsection{Subject and Presentation}
\textbf{Category Context.} Subject categories establish the visual context of the footage, covering people, animals, plants, food, vehicles, objects, and scene categories such as indoor, natural, and urban environments. Commerce footage additionally carries product-category data obtained through the existing video commerce categorization service. Subject and product categories describe different aspects of a sample: a person may be the visible subject, while the commercial category identifies the garment being demonstrated.

\noindent\textbf{Display Content.} Content labels identify the product information revealed by a demonstration. The taxonomy defines five principal content types, as shown in Table \ref{tab:table1}.
\begin{table}[h]
\caption{The five principal display-content categories used in e-commerce video annotation. Categories are defined by the product information presented in a demonstration, and multiple labels may be assigned to the same video.
}\label{tab:table1}
\centering
\scalebox{0.68}{
\begin{tabular}{c|c}
\hline
\textbf{Content label} & \textbf{Annotation criterion} \\
\hline
Overall appearance & The demonstration presents the product’s overall shape, outline, and visible exterior\\
Materials and craftsmanship & Attention is directed to surface texture, finish, or construction details\\
Function and performance & The product is operated or tested to demonstrate its function and visible outcome\\
Preparation and texture & The process of preparation and observable texture or consistency are presented\\
Structure and assembly & Internal components, opening mechanisms, assembly, disassembly, or changes in configuration are demonstrated\\
\hline
\end{tabular}
}
\end{table}

Content annotation permits multiple labels. A clip containing both an overall product view and a material close-up can therefore retain both labels, preserving the information covered by the demonstration.

\noindent\textbf{Presentation Form.} Form labels record how the product is presented, including demonstrations by human models, livestream explanations, handling by visible hands, flat lays, hanging displays, placement on a surface, suspended displays, and product self-rotation. Multiple applicable forms can be assigned to the same clip. Content and form are recorded separately: material details may be demonstrated through either a model presentation or hands-only handling, and the same presentation form may reveal several types of product information.

\subsubsection{Motion and Camera Labels}

\textbf{Motion Categories.} The taxonomy characterizes video dynamics through three categories. (1) Subject motion records movement and actions of the product or presenter, covering changes in position, pose, or physical configuration. (2) Camera motion records changes in viewpoint and framing produced by camera operation, with specific operations and directional variants defined in the camera hierarchy below. (3) Spatiotemporal change describes scene-level transformations in environmental conditions and spatial layout over the duration of a video.

\noindent\textbf{Camera Motion Types.} Camera annotations organize motion families, specific operations, and directional variants where applicable. The operation vocabulary covers static shots, tilting, panning, pushing in, pulling back, tracking, orbiting, camera rotation, pedestal movement, lateral sliding, and handheld capture. Directional labels distinguish operations such as left versus right pans and upward versus downward tilts. For example, the vertical-and-lateral motion family contains lateral sliding, which is further specified by its leftward or rightward direction. This hierarchy supports both broad grouping by camera behavior and comparison of specific operations.

\noindent\textbf{Motion Attribution.} Motion Attribution. Motion annotation also distinguishes product movement from camera operation when different motions produce similar changes in view. Product self-rotation describes movement of the item, an orbit describes camera movement around the subject, and camera rotation describes rotation of the image view. These cases receive distinct descriptors even when each changes the product’s apparent orientation. These distinctions determine which subject-motion and camera-type labels describe the observed movement.
\subsection{Caption Refinement}
\label{sec:captions}

\subsubsection{Visual Captioning and Verification}
Description Construction. Product-oriented description instructions guide the observation of visible attributes and display actions. The effective target window is sampled at approximately 4 FPS, with its final frame included to cover the ending state. Chinese visual descriptions are generated using Qwen3-VL-8B-Instruct (\cite{ref27}). These descriptions capture the product’s distinctive colors, outlines, structures, components, and patterns, following the demonstration to describe how its details are progressively revealed. The presentation is described through an ordered account of product handling, wearing, or other interactions, together with relevant changes in viewpoint and framing. This account distinguishes actions performed by the presenter or product from camera movements, with background context included where needed to explain the demonstration. Throughout, descriptions remain grounded in observable content, avoiding unsupported claims about product properties.

Description Verification. Visual captions provide supervision for both product appearance and display actions, making factual accuracy essential to their use in training. Newly generated captions in the main dataset therefore undergo a separate verification pass, in which an independent prompt directs the VLM to re-examine the same target window. The review checks whether product attributes are supported by visible details and whether the described actions follow the observed sequence, including the accuracy of any quoted product text. These checks guide caption revision so that the final description remains faithful to the product and its demonstration.

\subsubsection{Audio Description}
Audio descriptions complement visual captions with speech, environmental sounds, and music from the target audio track. Qwen3-Omni (\cite{ref45}) performs this annotation using audio-only input, following a comparison with joint audio–visual annotation on 50 samples. In the joint-input setting, screen text was sometimes interpreted as speech, visible actions prompted unsupported sound descriptions, and song lyrics were associated with product claims. Restricting annotation to the audio track keeps sound descriptions grounded in acoustic evidence and reduces interference from visual content.

The resulting descriptions distinguish product-related speech from other voices, environmental and physical sounds, and background music. Speech annotations preserve the original wording and language, while music descriptions characterize the background style and the presence of singing vocals. This separation retains the spoken content and acoustic context of the demonstration without treating lyrics as statements about the product. These audio descriptions are subsequently combined with the visual captions to form the multimodal text conditions.

\subsubsection{Language and Prompt Assembly}
Language Preparation. Bilingual text conditions are constructed from a shared visual description to preserve product attributes and action sequences across languages. English captions are translated directly from the finalized Chinese descriptions using text-only input, keeping their content anchored to the verified account of the target video. Training language is assigned at the product level, so that descriptions of the same product remain consistent in language.

Prompt Assembly. The selected visual caption and independently extracted audio description are combined into a multimodal prompt that specifies the product presentation and its accompanying sound. Image-role declarations connect this description to the supplied visual conditions. For first-and-last-frame conditioning, the images anchor the opening and ending states of the demonstration; for product-reference conditioning, they establish product identity and appearance while allowing the target scene and actions to follow the description. The assembled prompt preserves the original language of spoken content and distinguishes speech, environmental sounds, and background music within the MiniMax-H3 input format.

\subsection{Dataset Composition and Coverage}
\label{sec:data-scale}

\begin{figure}[h]
  \centering
  \includegraphics[width=\linewidth]{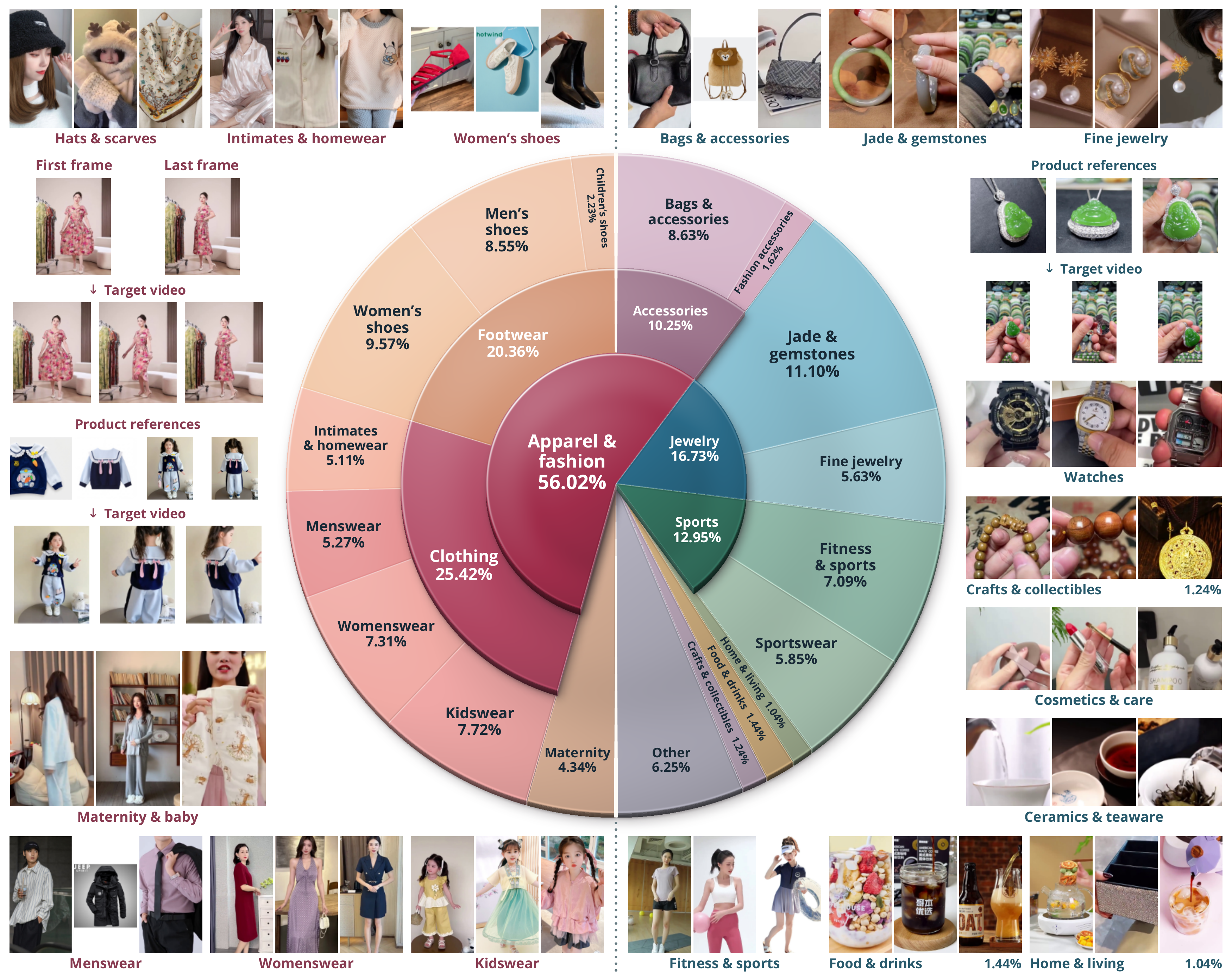}
  \caption{Composition of the product taxonomy. The surrounding panels show representative product images and illustrate two conditioning settings: the first and last video frames as input and multiple reference images.}
  \label{fig:data-composition}
\end{figure}

The dataset combines a primary collection of annotated e-commerce videos with supplementary video–text examples accompanied by product reference images. As shown in Figure \ref{fig:data-composition}, it contains more than 239.3K clips retained through temporal segmentation, automated screening, and human usability review. It spans 44 business categories, with substantial coverage of apparel, footwear, bags, jewelry, and sports products, alongside maternal products, cosmetics, and household goods. Camera motion, presentation form, display content, and visual quality annotations characterize the retained demonstrations and support subsequent sample preparation.

For supervised fine-tuning, these collections are consolidated into target-video records with corresponding visual references and descriptions. Product imagery associated with the same target is brought together during consolidation, while reference pairing supplies product views or temporally anchored keyframes according to the available material. Caption preparation adds product-centered visual descriptions, independently extracted audio information, and Chinese or English text conditions, following §§\ref{sec:display-labels}-\ref{sec:captions}. The assembled dataset contains approximately 288K samples, drawing on about 220K primary examples and 60K supplementary examples.

The final corpus provides 282.2K training samples, with the remaining approximately 2.8K samples reserved for validation and testing. Chinese and English descriptions contribute 145.3K and 142.5K samples, respectively, giving comparable coverage across the two languages. Among Ref2VA examples, 21.81\%, 17.25\%, 1.18\%, and 59.77\% use one, two, three, and four product reference images, respectively, exposing the model to both appearance-based and temporally anchored conditions during the supervised adaptation.

\section{Training}
\label{sec:skills}

The training framework builds on MiniMax-H3 and comprises supervised fine-tuning (SFT), multi-reward reinforcement learning, and joint optimization for few-step generation. SFT adapts the model to product demonstrations using the curated data, combining product-reference and first-and-last-frame conditioning to learn product appearance and display actions under different visual constraints. Multi-reward reinforcement learning provides explicit feedback on instruction alignment, perceptual quality, product fidelity, and spatio-temporal anomalies, targeting presentation requirements beyond supervised imitation. Joint optimization couples DMD2 (~\citep{yin2024dmd2}) distribution matching with reward-guided preference alignment, allowing the few-step generator to learn from quality feedback while remaining constrained by the teacher distribution. This formulation addresses generation quality and sampling efficiency within the same optimization process, with the aim of reducing inference cost and mitigating the instability of separate distillation and preference optimization.

\subsection{Architecture}
\label{sec:skill-evidence}

KwaiMuse builds on MiniMax-H3, using a diffusion transformer (DiT) to model video and audio in latent space. Target video frames and their accompanying audio are encoded by modality-specific variational autoencoders (VAEs), producing latent representations for conditional generation. Text and image conditions supply the product information and presentation instructions that guide the target audio–visual sequence.

Image conditioning follows two complementary encoding paths. The backbone’s Qwen3-VL encoder jointly processes the supplied images and textual prompt, producing instruction embeddings enriched with visual context. In parallel, the images are encoded by the video VAE and converted into visual condition tokens. These representations enter the DiT alongside the target audio and video tokens, allowing generation to draw on both the semantic interpretation of the references and their visual content.

For domain adaptation, product images and video keyframes are organized as different reference types according to the information they provide. Product images convey identity and appearance across views, while opening and ending keyframes serve as temporally anchored references that specify the demonstration’s boundary states. These reference roles are expressed through the accompanying prompt and the backbone’s corresponding condition layouts, providing the basis for adaptation across reference types in §\ref{sec:skill-review}.

\subsection{Supervised Fine-Tuning}
\label{sec:skill-review}

Supervised fine-tuning uses the 282.2K curated training examples described in §\ref{sec:data} to learn product appearance and presentation behavior across e-commerce categories. Each example pairs a target demonstration with visual references and a Chinese or English instruction, grounding the requested display actions in the appearance of the actual product.

\noindent\textbf{Reference-conditioned adaptation.} We fine-tune all parameters of a single DiT, with one conditioning layout per example. Training combines product-image references with temporally anchored keyframes to cover different constraints on commercial presentation. Product-image examples teach the model to relate supplied views to the product’s appearance throughout handling, wearing, and viewpoint changes. Keyframe examples uses the first and last frames of the effective target window to anchor the opening and ending states of the demonstration. These examples are jointly used to adapt the model across reference types, with captions connecting the referenced product to the intended actions and their temporal order.

\noindent\textbf{Audio–visual supervision.} Target videos and their original soundtracks provide paired supervision in latent space. Visual descriptions specify the product presentation, while independently extracted audio descriptions condition speech, environmental sounds, and music. Video and audio losses are computed separately and combined to update the shared DiT, bringing both modalities into the domain-adaptation objective. Fine-tuning updates the DiT parameters while keeping the vision-language encoder and the video and audio VAEs frozen.

\noindent\textbf{Training objective.}
We initialize the student with the released MiniMax-H3 FL2VA weights to build on its pretrained audiovisual generation capabilities. Because the released model is guidance-distilled, we use inverse classifier-free guidance with scale $g=4$ to estimate the unguided conditional prediction used in the standard flow-matching loss. For each modality, we compute
\[
  \widetilde v = \frac{v^{+}+(g-1)v^{-}}{g},
\]
where $v^{+}$ and $v^{-}$ are the student's positive and negative predictions, respectively. We stop gradients through $v^{-}$. For Ref2VA, the negative branch receives only an empty text prompt. Product images are omitted from both visual conditioning paths, so the guidance difference includes the effects of the text and product references.

We sample a shared timestep index and apply shifts of 12 for video and 3 for audio. This couples the audio and video denoising stages while allowing different noise levels. The flow-matching objective sums the video and audio losses with their respective schedule weights and a relative audio weight of 1.

To limit drift from the pretrained model, we compare the student's unadjusted positive predictions with those of a frozen copy of the initial FL2VA model, using identical positive conditions, noisy inputs, and timesteps. We add the video and audio mean squared prediction errors from this comparison to the objective with a coefficient of $0.003125$.

We fine-tune on the full training split for one epoch on 32 H200 GPUs with a global batch size of 32. The learning rate is warmed up to $2\times10^{-6}$ and then decays according to a cosine schedule.

\begin{figure}[tbp]
  \centering
  \includegraphics[width=\linewidth]{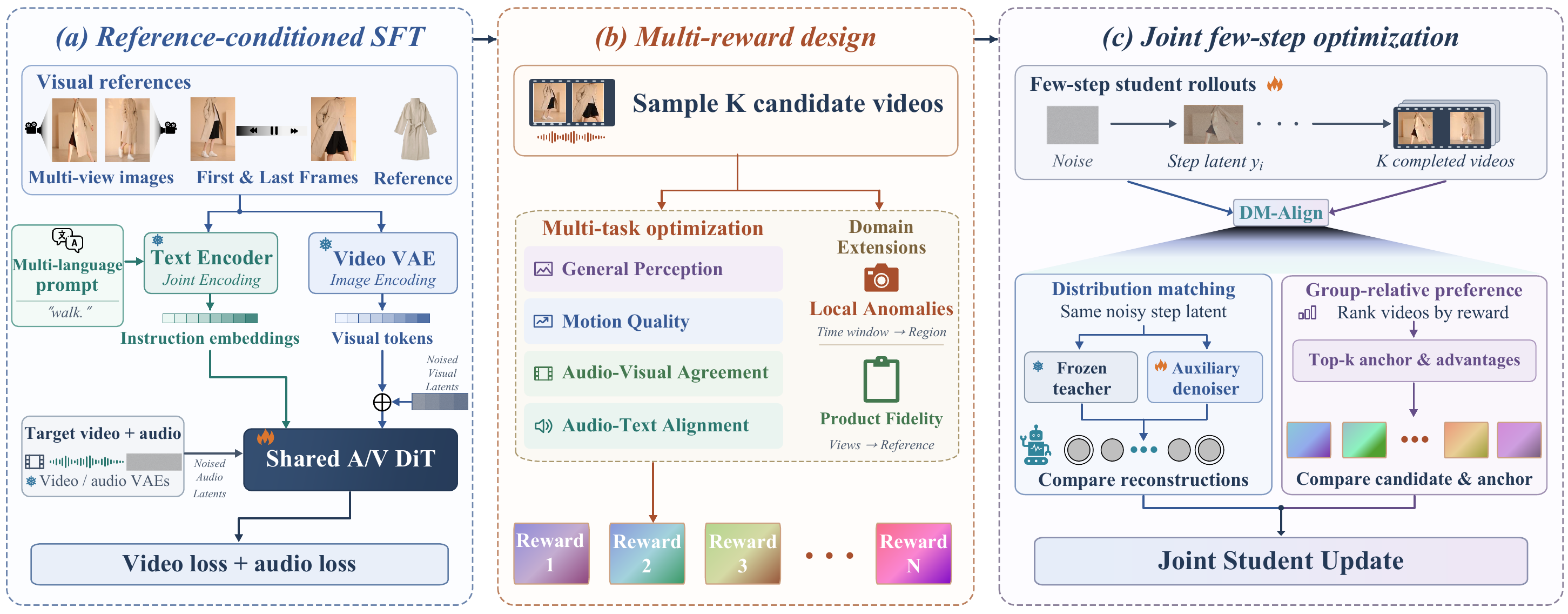}
  \caption{Overview of the proposed post-training framework. Figure (a) shows supervised fine-tuning of the shared audio-video backbone with text and visual conditions. Figure (b) evaluates sampled videos with general quality, cross-modal alignment, and product-specific reward signals. Figure (c) combines distribution matching with group-relative preference guidance to update the few-step student model.}
  \label{fig:presentation-skills}
\end{figure}
\subsection{Multi-Reward Reinforcement Learning}
\label{sec:skill-inference}

Videos generated from the same product reference and instruction can differ in how clearly they show the item, how naturally the demonstration unfolds, and how well the soundtrack fits the scene. Reinforcement learning uses these differences to refine the supervised policy. Our reward design therefore separates the intended feedback channels in Table \ref{tab:rewards} and Figure \ref{fig:presentation-skills}. 6 rewards assess frame-level visual preference, motion quality, instruction following, and cross-modal agreement. 

\subsubsection{General Quality and Cross-Modal Rewards}


\noindent\textbf{Frame-level visual preference}

HPSv3 (\cite{ref29}) predicts a preference score for each frame given a text prompt. Let $\mu_\theta(f_t,q)$ denote its predicted mean preference for frame $f_t$ under text q. Two ways of aggregating these predictions capture different aspects of the presentation. The general reward averages scores under the fixed prompt $q_0=\text{``A high-quality image''}$, giving every evaluated frame equal weight. The prompt-conditioned reward emphasizes the frames that best match the generation prompt, allowing a requested view to contribute even when it appears only briefly. For $T$ evaluated frames, the rewards are
\[
\begin{aligned}
r_{\mathrm{HG}}
&= \frac{1}{T}\sum_{t=1}^{T}\mu_\theta(f_t,q_0), \\
r_{\mathrm{HP}}
&= \frac{1}{k}\sum_{t\in\mathcal{I}_k(p)}\mu_\theta(f_t,p),
\qquad
k=\max\!\left(1,\left\lfloor 0.3T\right\rfloor\right).
\end{aligned}
\]
where $\mathcal{I}_k(p)$ contains the indices of the $k$ frames with the highest scores under $p$.

\noindent\textbf{Motion quality and instruction alignment}

VideoAlign (\cite{ref28}) evaluates how the demonstration unfolds over time. Its motion-quality score assesses movement in a grayscale version of the clip, while its text-alignment score assesses how closely the color video follows the requested demonstration. Let $v_g$ and $v_cd$ denote the grayscale and color versions of the same candidate. The two rewards are
  \[
  \begin{aligned}
  r_{\mathrm{MQ}}
  &= \frac{Q_{\mathrm{MQ}}(v_g,p)-\mu_{\mathrm{MQ}}}
           {\sigma_{\mathrm{MQ}}}, \\
  r_{\mathrm{TA}}
  &= \frac{Q_{\mathrm{TA}}(v_c,p)-\mu_{\mathrm{TA}}}
           {\sigma_{\mathrm{TA}}},
  \end{aligned}
  \]
where $Q_{\mathrm{MQ}}$ and $Q_{\mathrm{TA}}$ are the raw VideoAlign predictions.

\noindent\textbf{Audio–text and audio–visual alignment}

The generation prompt describes the intended presentation, while the generated video provides a second basis for judging the soundtrack. CLAP (\cite{ref30}) measures semantic agreement between the audio and the prompt. ImageBind (\cite{girdhar2023imagebind}) measures agreement between the audio and the visual content of the clip. Both rewards use cosine similarity in the corresponding model's embedding space,
\[
  \begin{aligned}
  r_{\mathrm{CLAP}}
  &= \cos\!\left(e_a^{C}(a),e_p^{C}(p)\right), \\
  r_{\mathrm{IB}}
  &= \cos\!\left(e_a^{I}(a),e_v^{I}(v)\right).
  \end{aligned}
\]
Here $e_a^{C}$ and $e_p^{C}$ are the CLAP audio and text encoders. The ImageBind representations $e_a^{I}(a)$ and $e_v^{I}(v)$ are aggregated across clips before their similarity is computed, yielding a measure of audio--visual agreement over the presentation as a whole.

\subsubsection{Spatiotemporal Anomaly Reward}

A product demonstration can follow the requested action even when a presenter's hand briefly gains an extra finger or the item being held disappears for a few frames. Such defects may occupy only a small part of the image and a short interval of the video. CaC (\cite{wang2026cac}) evaluates these cases by first identifying when a suspected anomaly occurs and then examining the affected region more closely.

\begin{table}[tbp]
\centering
\caption{Reward channels and their intended roles. The six-component H3 baseline comprises TA, MQ, two HPSv3 aggregations, ImageBind and CLAP. CaC and product-fidelity feedback are domain extensions to validate and integrate; the table does not imply that every channel is already active in one training run.}
\label{tab:rewards}
\small
\begin{tabularx}{\linewidth}{L{.22\linewidth}YY}
\toprule
\tabhead{Channel} & \tabhead{Feedback} & \tabhead{Scope} \\
\midrule
VideoAlign-TA & Text--video alignment & Requested content and display actions \\
VideoAlign-MQ & Motion quality & Plausibility and smoothness of the process \\
HPSv3 General / Percentile & Frame-based visual preference & Overall appearance and prompt-conditioned preferred frames \\
CaC & Localized anomaly feedback & Brief structural, interaction and temporal defects \\
Product-fidelity judge & Reference-grounded detail comparison & Structure, style, visible text and patterns \\
ImageBind & Audio--visual embedding similarity & Semantic compatibility of sound and visual content \\
CLAP & Audio--text embedding similarity & Compatibility of sound and the actual input prompt \\
\bottomrule
\end{tabularx}
\end{table}

\noindent\textbf{Learning to localize anomalies}

CaC learns from generated videos annotated with the anomaly type, the affected frame interval, and bounding boxes on individual frames. Single-frame supervision first teaches the model to recognize and locate a visible defect. Multi-frame supervision extends this judgment to defects that become apparent only as the action unfolds. Two-turn GRPO then links the two scales of observation. In the first turn, the model scans uniformly sampled frames and identifies a suspicious interval. In the second, it examines a denser set of frames from that interval and localizes the defect. Temporal intersection-over-union rewards the choice of interval, while mean bounding-box intersection-over-union on temporally matched frames rewards spatial precision.

\noindent\textbf{From localized evidence to a video reward}

The predicted interval and bounding boxes provide evidence for a final judgment about the video. For a candidate video v and instruction p, let $P_{\mathrm{norm}}$ and $P_{\mathrm{abn}}$ denote the probabilities that CaC assigns to the labels "normal" and "abnormal" at this decision. The reward passed to the video generator is
  \[
  r_{\mathrm{CaC}}(v,p)
  = \frac{P_{\mathrm{norm}}}
         {P_{\mathrm{norm}} + P_{\mathrm{abn}}}.
  \]
This score distinguishes candidates that receive the same label with different degrees of confidence. The normalized CaC and UnifiedReward scores were averaged so that candidates were evaluated on both local anomalies and overall presentation quality. Subject consistency and imaging quality also improved, with a small decrease in dynamic degree.

\subsubsection{Reference-Grounded Product Fidelity Reward}

A garment can move naturally throughout a demonstration while bearing the wrong lettering or displaying a printed motif on the wrong side. Detecting such errors requires a reference that shows which features belong to the product and where they appear. A two-stage evaluator first identifies views that permit a direct comparison with the target reference image, then scores the discrepancies visible in those views.

\noindent\textbf{Selecting comparable views}

Given a generated video $v$ and a target reference image $R$, the evaluator locates intervals in which the same side of the product is clearly visible. The opening frame provides context for the scene, while $R$ supplies the sole reference for judging fidelity. A change in pose or fabric drape can still leave the relevant features visible. Likewise, a clear view remains eligible when a detail is visibly wrong, since that discrepancy is precisely what the reward should capture. The evaluator samples up to five frames across eligible intervals, allocating samples according to interval duration.

\noindent\textbf{Scoring product fidelity}

The evaluator compares the selected frames jointly with $R$ under nine rules. Five cover product structure and style, two cover lettering, and two cover printed motifs. Each deduction requires a visible discrepancy and the frame or frames that establish it. For example, a missing pocket visible in three frames counts as one structural error. A pocket temporarily hidden by a hand provides insufficient evidence for a deduction. The same principle accommodates lighting changes and natural folds during handling or wear.

Let $n_j$ denote the number of distinct findings assigned to rule j, and let $d_j$ denote its fixed deduction per finding. For a video with comparable frames, the fidelity reward is

\[
  r_{\mathrm{fid}}(v,R)
  = \max\!\left\{1,\; 10-\sum_{j=1}^{9} d_j n_j\right\}.
\]

The deductions reflect the extent of the change. A minor construction detail costs one point, a missing key feature costs two, and replacement of the entire product costs six. For lettering and prints, a recognizable but distorted detail incurs a smaller deduction than one that disappears or changes identity. In a separate DiffusionNFT (\cite{ref31}) experiment on reference-conditioned generation, this score was combined with VideoAlign and HPSv3 rewards to evaluate product fidelity alongside motion quality, instruction alignment, and visual preference.

\subsubsection{Multi-Reward Policy Optimization}

For a given product reference and presentation instruction, the sampling policy generates several candidate videos. One candidate may follow the requested motion more closely, while another may pair the scene with a more suitable soundtrack. The rewards in Section~3.3.1 measure these differences on different numerical scales. The policy update therefore combines the relative preference expressed by each scorer among candidates generated under the same conditions.

\noindent\textbf{Estimating relative advantage}

Let \(r_{ij}\) be the score assigned to candidate \(i\) by reward \(j\), and let \(g\) denote its group of candidates. Each reward is standardized within the group before aggregation. The resulting scores are then standardized across the full rollout batch \(\mathcal B\) to obtain the advantage \(A_i\):

\[
  \begin{aligned}
  z_{ij}
  &= \frac{r_{ij}-\mu_{gj}}{\max(\sigma_{gj},\epsilon)}, \\
  S_i
  &= \sum_{j\in\mathcal J} w_j z_{ij},
  \qquad
  \mathcal J=\{\mathrm{HG},\mathrm{HP},\mathrm{MQ},\mathrm{TA},
               \mathrm{CLAP},\mathrm{IB}\}, \\
  A_i
  &= \frac{S_i-\mu_{\mathcal B}}{\max(\sigma_{\mathcal B},\epsilon)}.
  \end{aligned}
\]

Here \(\mu_{gj}\) and \(\sigma_{gj}\) are the mean and population standard deviation of reward \(j\) within group \(g\). The batch statistics \(\mu_{\mathcal B}\) and \(\sigma_{\mathcal B}\) are computed over the combined scores \(S_i\). All six rewards have unit weight, with \(\epsilon=10^{-6}\). A scorer that assigns the same value to every candidate in a group thus contributes zero to their relative preference.

\noindent\textbf{Updating the generation policy}

DiffusionNFT uses \(A_i\) to determine how strongly each generated example should be reinforced. Clipping the advantage at magnitude \(C\) gives a continuous preference weight
  \[
  \rho_i = \frac{1}{2}
         + \frac{\operatorname{clip}(A_i,-C,C)}{2C}.
  \]
For each candidate, training adds noise to its clean audio--visual latent \(x_{0,i}\). At the resulting noisy latent \(u_i\), the current policy and the sampling policy predict flow velocities \(v_{\theta,i}\) and \(v_{\mathrm{old},i}\). Their difference defines two predictions on opposite sides of the sampling policy,
  \[
  v_i^\pm
  = v_{\mathrm{old},i}
    \pm \beta\bigl(v_{\theta,i}-v_{\mathrm{old},i}\bigr).
  \]
Each prediction yields a clean-latent estimate \(\hat{x}_{0,i}^{\pm}=u_i-\tau_i\odot v_i^\pm\), where \(\tau_i\) is the noise coefficient. Writing \(e_i^\pm=\hat{x}_{0,i}^\pm-x_{0,i}\), the policy objective is
  \[
  \begin{aligned}
  \ell_i^\pm
  &= \frac{\langle(e_i^\pm)^2\rangle}
           {\operatorname{sg}\!\left[
              \max\!\left(\langle|e_i^\pm|\rangle,\delta\right)
            \right]}, \\
  \mathcal L_{\mathrm{NFT}}
  &= \frac{C}{\beta}\,
     \mathbb E_i\!\left[\rho_i\ell_i^+
                   +(1-\rho_i)\ell_i^-\right]
     + \kappa\,\mathbb E_i\!\left[
         \left\langle(v_{\theta,i}-v_{\mathrm{ref},i})^2\right\rangle
       \right].
  \end{aligned}
  \]
Angle brackets denote an average over latent dimensions, and \(\operatorname{sg}\) stops the gradient through the error scale. A positive advantage places more weight on reconstructing the candidate through \(v_i^+\); a negative advantage places more weight on \(v_i^-\). The final term limits drift from the reference policy's flow prediction. Only the current policy receives gradients. The training configuration uses \(C=5\), \(\beta=0.1\), \(\delta=10^{-5}\), and \(\kappa=10^{-4}\).

\subsubsection{Joint Optimization for Few-Step Generation}

KwaiMuse combines distribution matching and preference optimization to train a few-step video generator. The two objectives use evidence at different points in generation. At a selected denoising step, a frozen teacher provides a correction to the student's latent prediction. Once generation is complete, videos produced from the same product reference and instruction can be compared to determine which candidates better satisfy the presentation criteria. KwaiMuse brings both signals into the same student update through DMD2 and DM-GroupLoss.

\noindent\textbf{Distribution Matching for Few-Step Generation}

\noindent The distribution-matching component follows DMD2. The frozen teacher defines the target distribution, while an auxiliary denoiser learns from samples produced by the current student. Comparing how these two models reconstruct the same noisy latent provides a correction that tracks the student's evolving distribution.

\noindent Let \(y_i\) denote the latent predicted at a selected step of the student's trajectory under condition \(c\). For a noise level \(t\) and Gaussian noise \(\varepsilon_i\), define
\[
  F_t(y_i,\varepsilon_i)
  = (1-\sigma_t)y_i+\sigma_t\varepsilon_i,
  \qquad
  u_i=F_t(y_i,\varepsilon_i).
\]

\noindent The auxiliary denoiser fits a flow velocity \(v_\phi\) to student samples with the objective

\[
  \mathcal L_{\mathrm{aux}}(\phi)
  =
  \mathbb E_{i,t,\varepsilon_i}
  \left[
    \left\langle
      \bigl(v_\phi(u_i,t,c)-(\varepsilon_i-y_i)\bigr)^2
    \right\rangle
  \right],
  \]
where angle brackets denote an average over latent dimensions. Student samples are held fixed during this update. The estimated velocity gives the clean-latent prediction \(D_\phi(u_i,t,c)=u_i-\sigma_t v_\phi(u_i,t,c)\).

\noindent For the student update, the teacher evaluates the same noisy latent using classifier-free guidance. Let \(\hat y_{T,i}\) denote its clean-latent prediction and \(\hat y_{\phi,i}=D_\phi(u_i,t,c)\) the corresponding auxiliary prediction. The distribution-matching signal is

\[
  d_i^{\mathrm{DMD}}
  =
  \frac{\hat y_{\phi,i}-\hat y_{T,i}}
       {\left\langle |y_i-\hat y_{T,i}| \right\rangle}.
\]

\noindent The denominator scales the difference between the two predictions by the teacher's mean absolute reconstruction error for that sample. Both denoisers are held fixed when this signal is used to update the student.

\noindent\textbf{Group-Relative Preference Guidance}

\noindent DM-GroupLoss~\citep{lin2026dmalign} derives a preference signal from completed demonstrations. For each product reference and instruction, the student generates \(K>1\) candidates. Let \(x_i\) denote the final latent of candidate \(i\) and \(R_i\) the scalar reward assigned to its decoded video. The rewards serve two purposes. Their ordering identifies a set of preferred candidates, while their relative values determine how strongly each candidate contributes to the update. With \(\bar R\) and \(s_R\) denoting the group mean and sample standard deviation, respectively, the advantage and preference anchor are
\[
  A_i=\frac{R_i-\bar R}{s_R+10^{-8}},
  \qquad
  \bar x_+
  =\operatorname{sg}\!\left(
    \frac{1}{k}\sum_{j\in\mathcal I_+}x_j
  \right),
  \qquad
  k=\min(4,K),
\]

\noindent where \(\mathcal I_+\) indexes the \(k\) highest-scoring candidates and \(\operatorname{sg}\) denotes stop-gradient.

\noindent The auxiliary denoiser compares each candidate with the anchor at the same noise level \(t'\) and with the same noise realization \(\varepsilon'_i\). Sharing the perturbation allows the comparison to reflect differences between the two latents. Their clean-latent predictions and the resulting preference signal are

\[
  \begin{aligned}
  \hat x_i
  &=D_\phi\!\left(F_{t'}(x_i,\varepsilon'_i),t',c\right),\\
  \hat x_{+,i}
  &=D_\phi\!\left(F_{t'}(\bar x_+,\varepsilon'_i),t',c\right),\\
  \tilde d_i^{\mathrm{pref}}
  &=A_i\,
    \frac{\hat x_{+,i}-\hat x_i}
         {\left\langle|x_i-\hat x_i|\right\rangle}.
  \end{aligned}
\]

\noindent The signed advantage weights the prediction difference according to the candidate's standing within its group. The preference tensor is then rescaled, when necessary, to cap its mean absolute magnitude at \(0.8\), yielding \(d_i^{\mathrm{pref}}\).

\noindent At training step \(s\), the student receives the combined signal through a stop-gradient objective,

\[
  \begin{aligned}
  d_i
  &=\lambda_s d_i^{\mathrm{DMD}}
   +(1-\lambda_s)d_i^{\mathrm{pref}},\\
  \mathcal L_G(\theta)
  &=\frac{1}{2}\,
    \mathbb E_i\!\left[
      \left\langle
        \bigl(y_i-\operatorname{sg}(y_i-d_i)\bigr)^2
      \right\rangle
    \right].
  \end{aligned}
\]

\noindent Here \(\lambda_s\) controls the balance between distribution matching and preference guidance. The reward is evaluated on the completed video represented by \(x_i\), while the combined signal is applied at \(y_i\). This lets the quality of a finished demonstration inform an earlier denoising step while retaining teacher supervision at that step.

\section{E-ComVideoBench and Evaluation Design}
\label{sec:evaluation}

We evaluate generated product videos along six dimensions covering visual
quality, motion, consistency, semantics, audio-visual alignment, and
product-specific errors. Table \ref{tab:evaluation} summarizes the metrics
used in our comparisons. For systems evaluated with generated audio, we
additionally measure how closely the soundtrack matches the visual content
and the timing of on-screen events.

\begin{table}[tbp]
\centering
\small
\caption{Evaluation dimensions and metrics used in E-ComVideoBench.
Arrows indicate the preferred direction. Audio-visual metrics apply to
outputs with generated audio.}
\label{tab:evaluation}
\begin{tabularx}{\linewidth}{@{}L{.22\linewidth}L{.25\linewidth}Y@{}}
\toprule
\tabhead{Dimension} & \tabhead{Metrics} & \tabhead{Measured bias} \\
\midrule
Visual Quality
  & IQ$\uparrow$, AQ$\uparrow$
  & Frame-level image quality and aesthetic appeal. \\
Motion
  & MS$\uparrow$
  & Smoothness of motion between successive frames. \\
Consistency
  & SC$\uparrow$, BC$\uparrow$
  & Stability of the subject and background appearance across frames. \\
Semantics
  & OC$\uparrow$
  & Overall agreement between the generated video and its text prompt. \\
Audio-Visual Alignment
  & IB-AV$\uparrow$, AV-Align$\uparrow$, Javis$\uparrow$, CAVP$\uparrow$
  & Semantic correspondence and temporal alignment between sound and image. \\
Anomaly Rate \& Fidelity
  & AR$\downarrow$, PF$\uparrow$
  & Frequency of visible anomalies and fidelity to the reference product
    in comparable views. \\
\bottomrule
\end{tabularx}
\end{table}

\subsection{The details of E-ComVideoBench}
\label{sec:benchmark}

E-ComVideoBench targets approximately 2,000 cases drawn from high-quality online product videos and organized by second-level merchandise category. Each case associates the product references, a brief user request, the relevant display labels and an available high-quality source video. Coverage includes different display forms, reference counts and single-/multi-shot requirements. Category quotas and the final number of valid cases are to be recorded after curation.

\noindent The proposed split separates source videos, near duplicates and confirmed products from the generator's training data. It products and source videos are also excluded from Skill-pattern mining so that presentation selection is evaluated on held-out material. The case definition retains a short request for evaluating presentation Skills and a generation-ready prompt for comparing generator versions. A source video supplies an example display and annotation evidence, while evaluation allows other valid realizations of the requested display.

\paragraph{Matched-product comparisons.}
\Cref{tab:product-i2v,tab:product-ref2v,tab:product-closed-ref2v} present the I2V, reference-to-video, and closed-source comparisons on E-ComVideoBench. We report AR as the percentage of videos flagged as anomalous and PF on a 1-10 scale. \Cref{sec:dimensions} describes the evaluation
procedure for each metric.

\begin{table*}[t]
\centering
\small
\caption{Quantitative comparison of KwaiMuse with other open-source methods on the image-to-video task in E-ComVideoBench. The evaluation includes VBench metrics, along with anomaly rate and product fidelity.}
\label{tab:product-i2v}
\resizebox{\textwidth}{!}{%
\begin{tabular}{lrrrrrrrr}
\toprule
& \multicolumn{2}{c}{Visual Quality} & \multicolumn{1}{c}{Motion} & \multicolumn{2}{c}{Consistency} & \multicolumn{1}{c}{Semantics} & \multicolumn{2}{c}{Anomaly Rate \& Fidelity} \\
\cmidrule(lr){2-3}\cmidrule(lr){4-4}\cmidrule(lr){5-6}\cmidrule(lr){7-7}\cmidrule(lr){8-9}
Method & IQ$\uparrow$ & AQ$\uparrow$ & MS$\uparrow$ & SC$\uparrow$ & BC$\uparrow$ & OC$\uparrow$ & AR$\downarrow$ & PF$\uparrow$ \\
\midrule
Wan 2.2 TI2V-5B \cite{ref36} & 67.68 & 47.16 & 96.94 & 83.80 & 87.49 & \underline{9.90} & 70.12 & 7.90 \\
Wan 2.2 I2V-A14B \cite{ref36}& 70.45 & 53.63 & 98.89 & \textbf{94.21} & \underline{93.73} & 9.40 & 36.53 & \underline{8.06} \\
HunyuanVideo 1.5 \cite{ref37} & 69.06 & 50.38 & 98.61 & 82.90 & 88.95 & 9.87 & 41.63 & 7.69 \\
LTX 2.3 Dev \cite{ref34} & \underline{71.77} & 46.86 & 98.23 & 79.50 & 86.12 & \textbf{10.39} & 52.12 & 7.30 \\
LingBot-Video \cite{ref35} & 70.02 & \textbf{54.97} & \underline{98.99} & \underline{92.77} & \textbf{93.88} & 7.59 & \underline{11.99} & \textbf{8.23} \\
MiniMax-H3 \cite{ref39} & 71.69 & \underline{54.48} & {98.80} & {89.56} & 91.61 & 8.98 & {12.74} & 7.79 \\
\midrule
\textbf{Ours} & \textbf{74.39} & {53.64} & \textbf{99.21} & 88.06 & 89.74 & 6.84 & \textbf{7.93} & 7.34 \\
\bottomrule
\end{tabular}}
\end{table*}

\begin{table*}[t]
\centering
\small
\caption{Quantitative comparison of reference-to-video generation methods. We compare KwaiMuse variants with other relevant open-source methods in E-ComVideoBench. We report VBench metrics, anomaly rate, and product fidelity.}
\label{tab:product-ref2v}
\resizebox{\textwidth}{!}{%
\begin{tabular}{lrrrrrrrr}
\toprule
& \multicolumn{2}{c}{Visual Quality} & \multicolumn{1}{c}{Motion} & \multicolumn{2}{c}{Consistency} & \multicolumn{1}{c}{Semantics} & \multicolumn{2}{c}{Anomaly Rate \& Fidelity} \\
\cmidrule(lr){2-3}\cmidrule(lr){4-4}\cmidrule(lr){5-6}\cmidrule(lr){7-7}\cmidrule(lr){8-9}
Method & IQ$\uparrow$ & AQ$\uparrow$ & MS$\uparrow$ & SC$\uparrow$ & BC$\uparrow$ & OC$\uparrow$ & AR$\downarrow$ & PF$\uparrow$ \\
\midrule
VACE-14B \cite{ref40} & \underline{74.16} & 51.42 & 98.42 & 86.12 & 90.20 & 9.39 & 65.76 & 7.56 \\
OmniWeaving \cite{ref41} & 73.29 & 49.08 & 98.70 & 80.33 & 86.16 & \underline{9.82} & 57.74 & 6.39 \\
LoomVideo \cite{ref33} & 72.97 & \textbf{55.92} & \underline{99.06} & \underline{95.20} & \underline{94.53} & 7.80 & 27.17 & 7.71 \\
MAGI-2 Preview \cite{ref42} & 73.73 & \underline{54.97} & 98.21 & 84.66 & 89.38 & \textbf{10.35} & 49.62 &7.45 \\
MiniMax-H3 \cite{ref39} & 74.08 & 54.42 & 98.71 & 90.04 & 92.07 & 8.33 & 14.89 & \textbf{8.18} \\
\midrule
\textbf{Ours} (SFT) & \textbf{74.54} & 54.52 & 98.60 & 94.58 & 94.42 & 8.21 & \underline{13.52} & \underline{7.95} \\
\textbf{Ours} (DM-Align) & 73.67 & 54.35 & \textbf{99.50} & \textbf{99.23} & \textbf{97.64} & 8.36 & \textbf{8.14} & 7.47 \\
\bottomrule
\end{tabular}}
\end{table*}

\begin{table*}[t]
\centering
\small
\caption{Quantitative comparison of KwaiMuse with the closed-source methods on the E-ComVideoBench reference-to-video task. We report metrics for visual quality, audio–visual alignment, and product fidelity.}
\label{tab:product-closed-ref2v}
\resizebox{\textwidth}{!}{%
\begin{tabular}{lrrrrrrrrrrrr}
\toprule
& \multicolumn{2}{c}{Visual Quality} & \multicolumn{1}{c}{Motion} & \multicolumn{2}{c}{Consistency} & \multicolumn{1}{c}{Semantics} & \multicolumn{4}{c}{Audio-Visual Alignment} & \multicolumn{2}{c}{Anomaly Rate \& Fidelity} \\
\cmidrule(lr){2-3}\cmidrule(lr){4-4}\cmidrule(lr){5-6}\cmidrule(lr){7-7}\cmidrule(lr){8-11}\cmidrule(lr){12-13}
Method & IQ$\uparrow$ & AQ$\uparrow$ & MS$\uparrow$ & SC$\uparrow$ & BC$\uparrow$ & OC$\uparrow$ & IB-AV$\uparrow$ & AV-Align$\uparrow$ & Javis$\uparrow$ & CAVP$\uparrow$ & AR$\downarrow$ & PF$\uparrow$ \\
\midrule
Vidu3 Q3 Pro \cite{ref32} & 72.26 & 57.48 & 98.17 & \underline{90.49} & \underline{93.00} & \underline{8.44} & 0.1079 & 0.2283 & 0.0617 & \underline{0.7973} & 10.71 & 8.14 \\
HappyHorse 1.0 \cite{ref43} & \underline{74.12} & 51.91 & 98.16 & 85.97 & 90.56 & 7.73 & 0.1226 & \underline{0.3307} & 0.0788 & 0.7873 & 16.49 & 7.60 \\
Kling O3 \cite{ref44} & 74.05 & \textbf{58.37} & \underline{98.89} & 88.79 & 92.07 & 8.26 & 0.1145 & 0.1952 & 0.0613 & 0.7916 & \underline{10.09} & \textbf{8.51} \\
Wan 3.0 \cite{ref36} & \textbf{75.32} & \underline{57.93} & 98.74 & 89.37 & 92.22 & \textbf{9.20} & \textbf{0.1479} & 0.2391 & \underline{0.1020} & 0.7907 & 14.34 & \underline{8.43} \\
\midrule
\textbf{ Ours } & 73.67 & 54.35 & \textbf{99.50} & \textbf{99.23} & \textbf{97.64} & 6.36 & \underline{0.1434} & \textbf{0.4141} & \textbf{0.1196} & \textbf{0.8001} & \textbf{8.14} & 7.47 \\
\bottomrule
\end{tabular}}
\end{table*}

\subsection{Product-Display Evaluation Dimensions}
\label{sec:dimensions}

We use six metrics from VBench~\citep{huang2024vbench} to evaluate
visual quality, motion, consistency, and semantics. For videos with
generated audio, we also report four audio-visual alignment metrics.
Two additional measures, anomaly rate and product fidelity, address
errors specific to product demonstrations.

\paragraph{Visual quality and motion.}
Imaging Quality (IQ) measures frame-level degradation, including blur,
noise, and overexposure. Aesthetic Quality (AQ) assesses the visual
appeal of individual frames, including composition and color harmony.
Motion Smoothness (MS) uses a frame interpolation model to assess the
continuity of movement between successive frames.

\paragraph{Consistency and semantics.}
Subject Consistency (SC) and Background Consistency (BC) measure how
stable the subject and scene appear over time using DINO and CLIP
frame features, respectively. Overall Consistency (OC) measures
video--text alignment using the similarity between the ViCLIP
representations of the generated video and its prompt.

\paragraph{Audio-visual alignment.}
For videos with generated audio, we report four metrics used in the
evaluation of AVC-Reward~\citep{wu2026avcreward}. IB-AV measures
semantic agreement through the cosine similarity of ImageBind audio and
video embeddings. CAVP measures audio--video correspondence using a
model trained for cross-modal matching. AV-Align compares the timing
of audio onsets with peaks in visual motion, and JavisScore (Javis)
measures audio--video similarity within short temporal windows.
Together, these scores capture both whether the sound fits the scene
and whether it accompanies the corresponding visual event.

\paragraph{Anomaly rate and product fidelity.}
We define Anomaly Rate (AR) at the video level. We uniformly subsample
each generated video in time by retaining every fourth frame. Given the
ordered frame sequence and the evaluation prompt, Kimi K3.1 Pro (\cite{ref38}) assigns a binary label indicating whether the demonstration contains a visible anomaly, such as a product component disappearing during handling. We report AR as the percentage of videos with a valid judgment that
are labeled anomalous.

Product Fidelity (PF) measures how faithfully the generated video
depicts the specific item in the reference image. We first downsample
the video and provide the sampled frames and the reference image to
Kimi K3.1 Pro. It selects the sequence of frames that show the product
from the same viewpoint as the reference. Our product-fidelity model
then scores the selected sequence on a scale from 1 to 10 according to
how closely the visible structure, lettering, and patterns match the
reference product. Higher scores indicate closer agreement.

\subsection{Automatic Scores and Human Comparisons}
\label{sec:human}

The available project work includes automatic fidelity scoring and human preference comparisons, but it does not establish one complete automatic-plus-business-review rubric across all proposed dimensions. Benchmark construction therefore specifies these roles explicitly. Automatic tools provide repeatable diagnostic scores and candidate problem locations. Human review verifies product-specific issues, checks display suitability and compares outputs from competing settings.

\noindent For pairwise comparisons, reviewers receive the same case information and two anonymized, randomly ordered outputs. They can prefer either output or judge them equivalent; the report should state the prompt and reference context shown to reviewers and how ties are handled. Preference proportions and their evaluation sample counts are reported by comparison. These details describe the proposed benchmark protocol rather than an already completed annotation campaign.

\noindent Evaluation results serve model assessment and diagnosis. They identify dimensions and product categories that improve, remain unchanged or regress, and point to examples for data supplementation, Skill revision or reward calibration. They do not automatically become a training reward or a positive training sample. Any later reuse in training is a separate data-selection decision.

\subsection{Comparison with image-to-video methods.}
KwaiMuse achieves the highest imaging quality in Table \ref{tab:product-i2v},
leading the closest baseline, LTX-video (\cite{ref34}), by 2.62 \%. It also ranks second in aesthetic quality and narrowly leads LingBot-Video (\cite{ref35}) in motion smoothness. The temporal metrics reveal a more specific distinction: KwaiMuse scores highest on the smoothness of frame transitions, while LingBot-Video and Wan (\cite{ref36}) both score higher on the consistency of the subject and background across frames. For product demonstrations, reference fidelity and video--text alignment remain the main limitations. Most baselines reproduce the reference item more faithfully, and all achieve higher alignment with the prompt.

\subsection{Comparison with reference-to-video methods.}
On the reference-to-video benchmark Table \ref{tab:product-ref2v}, the SFT
variant achieves the highest imaging quality and ranks second only to
MiniMax-H3 in product fidelity. It also narrows the gap to LoomVideo (\cite{ref33}) in both subject and background consistency. With DM-Align, KwaiMuse overtakes LoomVideo on both measures, leading by 4.03 \% in subject consistency, and achieves the highest motion smoothness. These gains
in temporal coherence are accompanied by lower product fidelity and video-text alignment than the SFT variant, highlighting the remaining challenge of preserving reference details throughout the requested demonstration.

\subsection{Comparison with closed-source models.}
KwaiMuse shows its clearest visual advantage in temporal consistency
(Table \ref{tab:product-closed-ref2v}). It leads the closest baseline,
Vidu3-Pro (\cite{ref32}), by 8.74 \% in subject consistency and also achieves the highest scores for background consistency and motion smoothness. This advantage extends to audio-visual alignment, where KwaiMuse ranks first on three of the four metrics. The closed-source baselines score higher on both video-text alignment and reference-based product fidelity. The latter gap is particularly relevant to e-commerce, where details such as lettering and printed patterns must remain consistent across frames and match the specific item shown in the reference images.

\subsection{Pairwise Preference Evaluation}
\label{sec:pairwise-preference}

\begin{figure}[htbp]
  \centering
  \includegraphics[width=\linewidth]{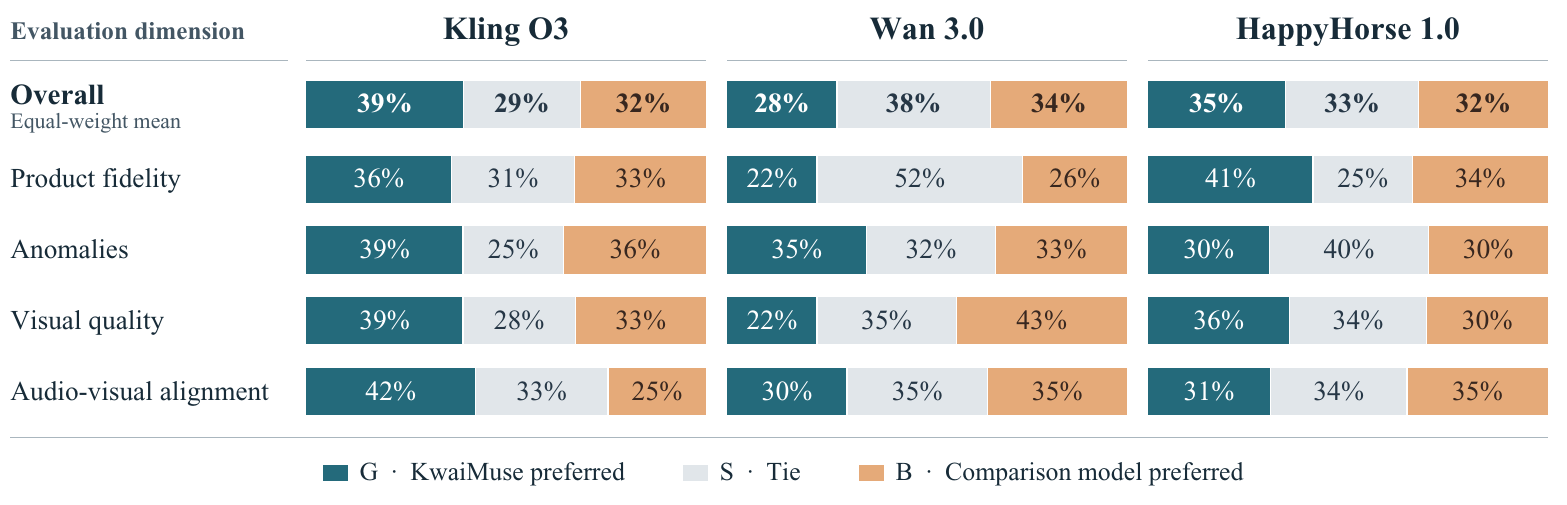}
  \caption{Pairwise preference results for KwaiMuse against three
    closed-source video generation models. Each bar shows the percentage
    of judgments favoring KwaiMuse (G), indicating a tie (S), or
    favoring the comparison model (B). The Overall row gives the
    unweighted mean across the four evaluation dimensions. Percentages
    are rounded to the nearest integer.}
  \label{fig:pairwise-preference}
\end{figure}

As shown in Figure \ref{fig:pairwise-preference}, KwaiMuse is preferred more
often than Kling O3 on all four dimensions. The clearest difference is
in audio-visual alignment, where 42\% of judgments favor KwaiMuse and
25\% favor Kling O3. Against Wan~3.0, visual quality accounts for the
largest preference gap in Wan's favor, while roughly half of the
product-fidelity comparisons end in a tie. The comparison with
HappyHorse~1.0 is close overall. Product fidelity is KwaiMuse's
strongest dimension in this pairing, while HappyHorse holds a slight
edge in audio-visual alignment.

\subsection{Visualization}
\begin{figure}[h]
  \centering
  \includegraphics[width=5in]{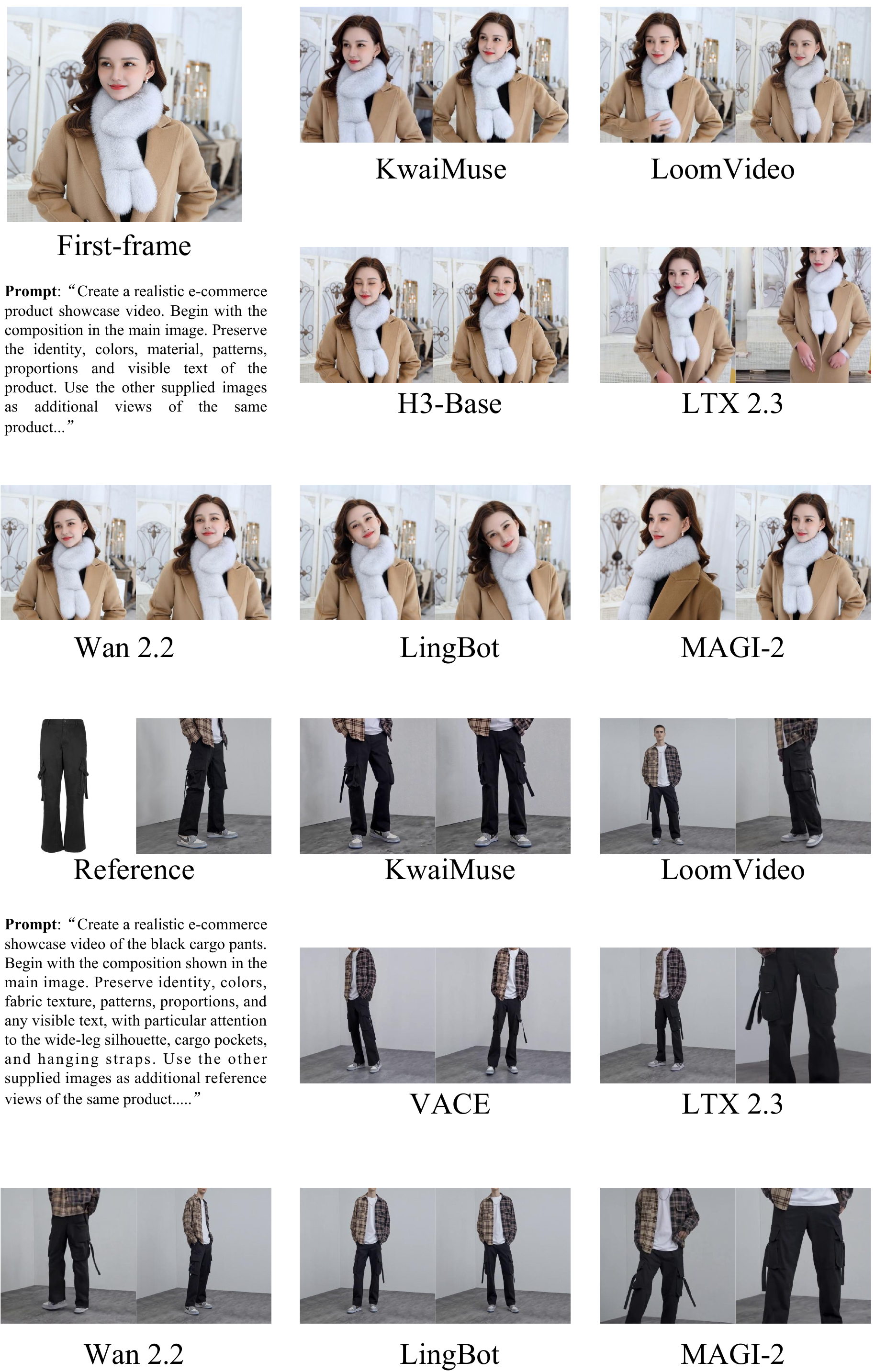}
  \caption{Qualitative comparisons on e-commerce video generation tasks (1/2).}
  \label{case1}
\end{figure}

Figure \ref{case1} presents qualitative comparisons between KwaiMuse and representative baselines on e-commerce product showcase video generation. Each example includes the input reference image(s), generation prompt, and selected frames from the generated videos, complementing the quantitative evaluation with a direct view of instruction following, product fidelity, appearance consistency, and visual quality. The examples span scarves, cargo pants, printed dresses, coats, and belted suits, allowing close inspection of how each method preserves material textures, garment silhouettes, patterns, and structural details across changes in pose, viewpoint, and camera framing.

\begin{figure}[h]
  \centering
  \includegraphics[width=5in]{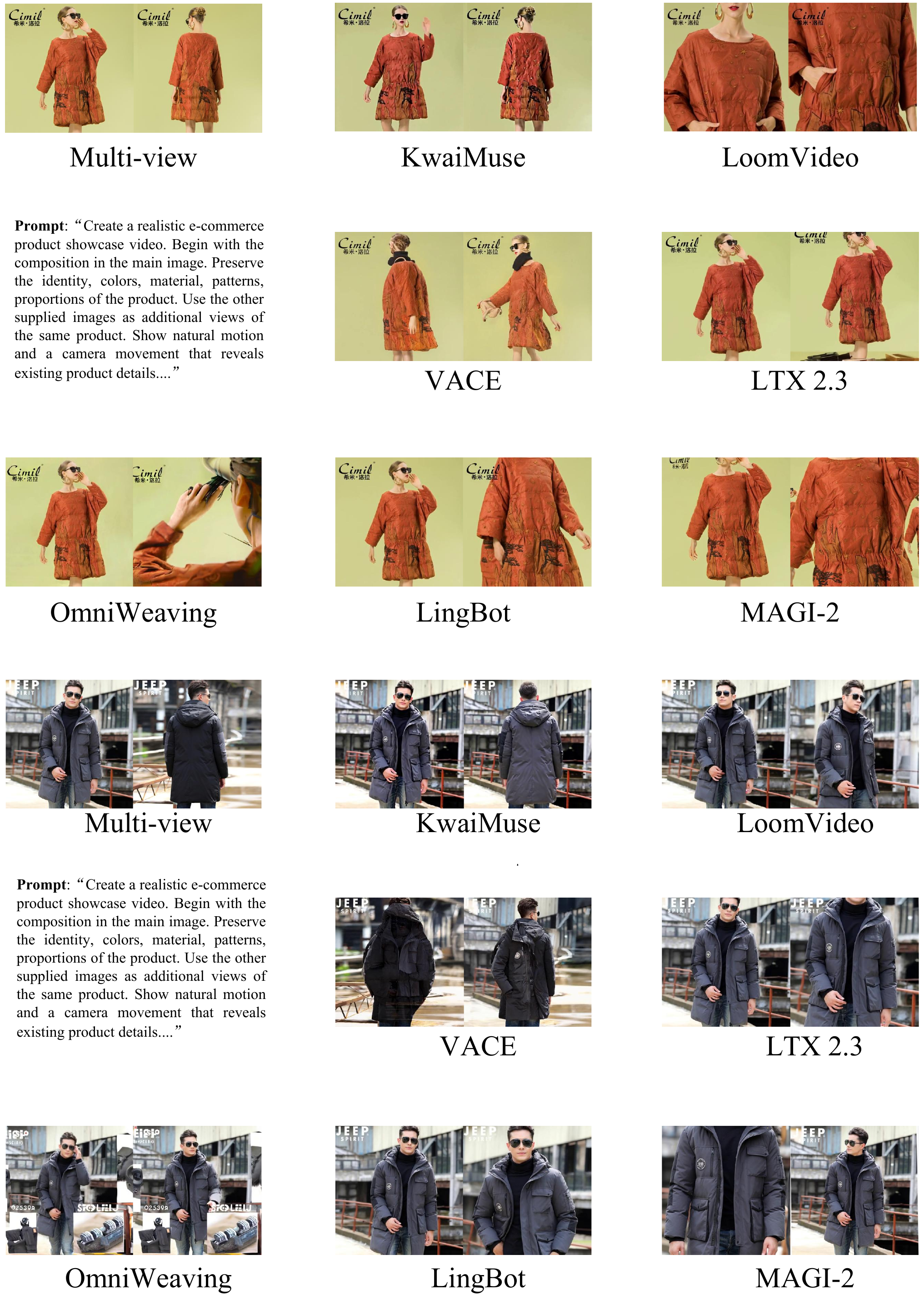}
  \caption{Qualitative comparisons on e-commerce video generation tasks (2/2).}
  \label{case2}
\end{figure}

\begin{figure}[h]
  \centering
  \includegraphics[width=\linewidth]{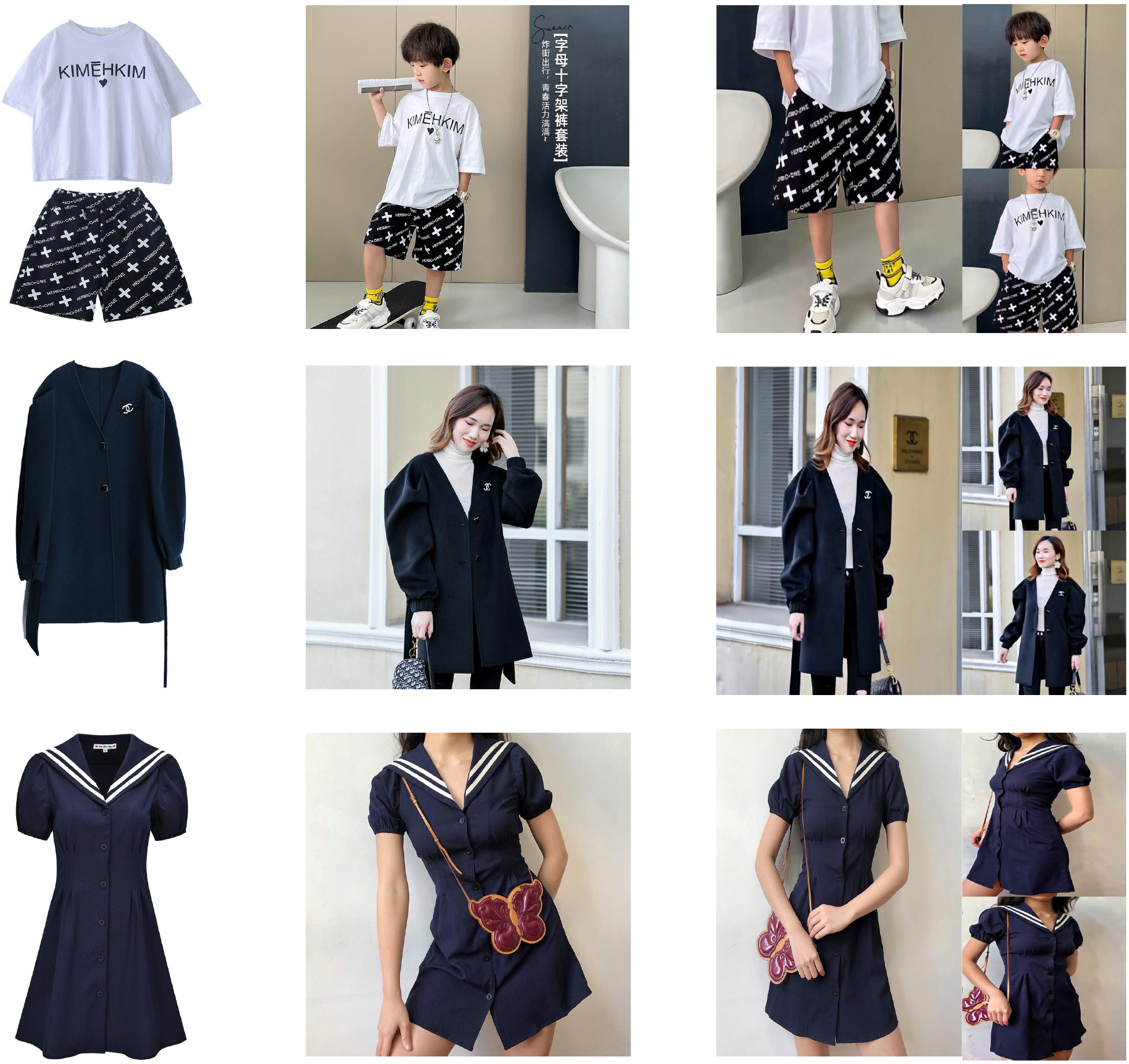}
  \caption{Clothing presentation examples from KwaiMuse.}
  \label{case3}
\end{figure}

\noindent Figure \ref{case2} presents qualitative comparisons on multi-view-conditioned e-commerce video generation. Each comparison shows the input reference image(s), generation prompt, and selected video frames from KwaiMuse and representative baselines, complementing the quantitative results with a direct view of instruction following, product fidelity, consistency across views and frames, and visual quality. The examples cover fashion accessories and garments, illustrating how different methods preserve product identity, textures, patterns, and structural details under changes in viewpoint, pose, and camera framing. Figure \ref{case3} provides additional clothing presentation examples.

\clearpage

\section{Conclusion}
\label{sec:conclusion}

We describe KwaiMuse, a framework for generating e-commerce videos that show how a product looks and how it is used while preserving the details that identify it. Drawing on display patterns from merchant videos, its presentation Skills turn a brief request into instructions for which views to show and how to demonstrate the product. The generator learns these demonstrations from 282.2K training examples with Chinese or English captions, using product images or keyframes as visual references. Complementary rewards assess visual quality, audio–visual alignment, product fidelity, and the physical plausibility of motion. For few-step generation, KwaiMuse combines teacher supervision with preference feedback from completed demonstrations. On E-ComVideoBench, DM-Align improves motion smoothness and the temporal
consistency of both the subject and the background over the SFT model. The SFT model retains a higher product fidelity score, highlighting the challenge of preserving the exact appearance of an item as it moves. Future work will examine how well fine details survive changes in viewpoint and how few-step sampling affects the trade-off between fidelity and latency.

\subsection*{Contribution}
\label{sec:contribution}
 
\noindent
\textbf{Core Contributors} (listed alphabetically): Boheng Zhang, Dewen Fan, Fan Yang, Fei Zuo, Huan Ouyang, Jianzhong Xu, Weiquan Xu, Wenwu Ou, Xinran Deng, Yibing Han, Zeyang Chen

\medskip
\noindent
\textbf{Major Contributors} (listed alphabetically): Huaiqing Wang, Jia Sun, Jiuzhou Lin, Jiyuan Wang
\clearpage
\bibliographystyle{abbrvnat}
\bibliography{main}
\clearpage
\appendix

\end{document}